%% file: main.tex
\documentclass[cameraready,twocolumn]{template/mac_automl_xmu_blue}
\RequireXeTeX

\usepackage{arydshln}
\input{layout}

\setleftheadercontent{%
  \headerlogospace{1.6mm}%
  \headerlogo[-0.08\height]{10mm}{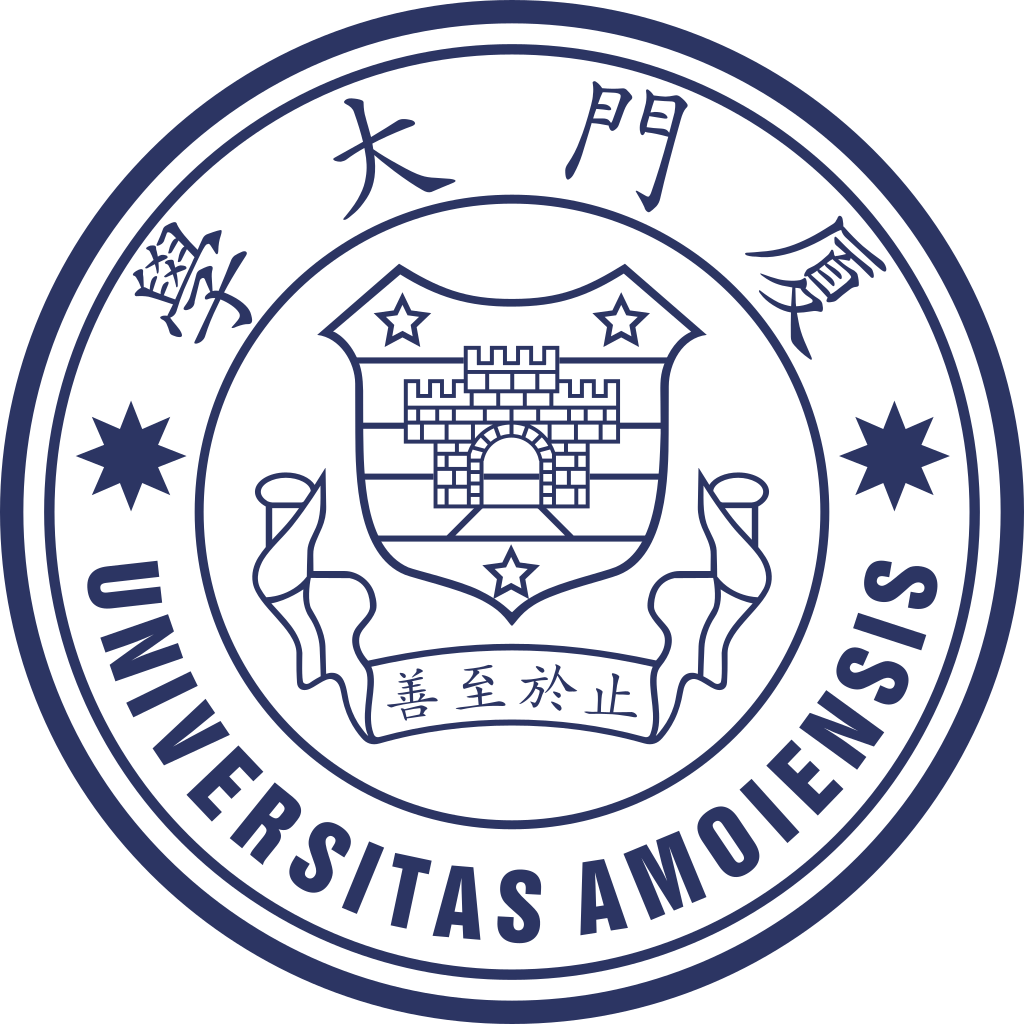}%
  \headerlogospace{2.8mm}%
  \headerlogo[-0.05\height]{9mm}{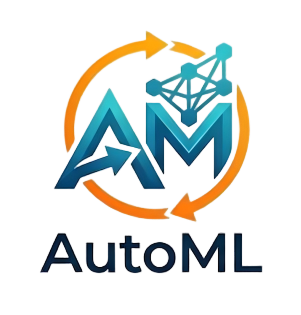}%
}
\setrightheadericon{}
\setrunningheadericon{%
  \headerlogospace{1.2mm}%
  \headerlogo[-0.03\height]{6.5mm}{assets/branding/automl.png}%
}
\setheadergroupname{MAC-AutoML}

\title{SourceKV: Efficient KV Retrieval for Long-Context LLM Inference via Head-Level Index Sharing}
\setfrontauthors{%
  {\fontsize{10.5}{12.6}\selectfont
  \authorrow{\authorentry{Chengwu Long}{1}, \authorentry{Weizhong Huang}{1}, \authorentry{Yue Zhang}{1}, \authorentry{Zhipiao Liu}{2},}%
  \authorrow{\authorentry{Xutao Weng}{2}, \authorentry{Yiwu Yao}{2}, \authorentry{Zhixiang Ren}{3*}, \authorentry{Yan Zhang}{1*}}%
  }
}
\setfrontaffiliations{%
  {\sffamily\fontsize{8.8}{10.6}\selectfont
  \affiliationline{\authormark{1}Xiamen University, Xiamen, China\quad \authormark{2}Huawei Technologies Ltd., China}
  \affiliationline{\authormark{3}LingQiong AI Lab, Shanghai Smart Logic Technology, Shanghai, China}
  }
}
\setfrontcontact{%
  \contactline{\sffamily\fontsize{8}{9.4}\selectfont
  \authormark{*}Corresponding author.\quad
  \href{mailto:jason.zhixiang.ren@outlook.com}{jason.zhixiang.ren@outlook.com}, \href{mailto:bzhy986@xmu.edu.cn}{bzhy986@xmu.edu.cn}}
}
\usecustomauthorlayout
\patchcmd{\affiliationlist}{\vspace{2.8mm}}{}{}{\PackageError{SourceKV}{Affiliation spacing patch failed}{}}
\abstract{\input{content/abstract}}

\begin{document}
\maketitle
\paperbodylayout
\input{content/body}

\input{main.bbl}
\end{document}

%% file: layout.tex
\usepackage{fix-cm}
\fancypagestyle{firststyle}{%
  \fancyhf{}
  \fancyhead[L]{\firstpageheaderlogos}
  \fancyfoot[C]{\sffamily\fontsize{8.6}{10}\selectfont\thepage}
}

\renewcommand{\authorrow}[1]{\makebox[\linewidth][c]{#1}\par\vspace{1.2pt}}
\makeatletter
\renewcommand{\@toptitlebar}{%
  {\color{omniaccent!88!black}\hrule height 2.4pt}
  \vskip 1.25mm
}
\renewcommand{\@bottomtitlebar}{%
  \vskip 1.25mm
  {\color{omniaccent!88!black}\hrule height 2.4pt}
}
\patchcmd{\mymaketitle}{\vspace*{-4.8mm}}{\vspace*{-3.8mm}}{}{\PackageError{SourceKV}{Title offset patch failed}{}}
\patchcmd{\mymaketitle}{\vskip 4.0mm}{\vskip 1.25mm}{}{\PackageError{SourceKV}{Title spacing patch failed}{}}
\patchcmd{\mymaketitle}{\authorlist \vskip 2.4mm}{\authorlist \vskip 0.6mm}{}{\PackageError{SourceKV}{Author spacing patch failed}{}}
\patchcmd{\mymaketitle}{\vskip 2.6mm}{\vskip 0.6mm}{}{\PackageError{SourceKV}{Abstract spacing patch failed}{}}
\patchcmd{\mymaketitle}{top=4.1mm}{top=3.1mm}{}{\PackageError{SourceKV}{Abstract top padding patch failed}{}}
\patchcmd{\mymaketitle}{bottom=4.2mm}{bottom=3.2mm}{}{\PackageError{SourceKV}{Abstract bottom padding patch failed}{}}
\patchcmd{\mymaketitle}{\vskip 1.8mm}{\vskip 0.6mm}{}{\PackageError{SourceKV}{Abstract heading spacing patch failed}{}}
\makeatother
\setcitestyle{authoryear,round,semicolon,aysep={}}
\setlist[itemize]{leftmargin=13pt,itemsep=0.5pt,topsep=4pt,parsep=2pt}
\makeatletter
\newcommand{\paperbodylayout}{%
  \flushbottom\sloppy\frenchspacing
  \let\cite\citep
  \def\NAT@sort{0}%
  \def\encodingdefault{T1}\renewcommand{\rmdefault}{ntxtlf}%
  \def\UrlFont{\fontencoding{T1}\fontfamily{pcr}\selectfont}%
  \normalfont
  \renewcommand{\normalsize}{\@setfontsize\normalsize{10}{11}}%
  \renewcommand{\small}{\@setfontsize\small{9}{10}}%
  \renewcommand{\footnotesize}{\@setfontsize\footnotesize{9}{10}}%
  \normalsize
  \setlength{\parindent}{10pt}\setlength{\parskip}{0pt plus 1pt}%
  \setlength{\abovedisplayskip}{7pt plus2pt minus5pt}%
  \setlength{\belowdisplayskip}{\abovedisplayskip}%
  \setlength{\abovedisplayshortskip}{0pt plus3pt}%
  \setlength{\belowdisplayshortskip}{4pt plus3pt minus3pt}%
  \setlength{\textfloatsep}{26pt plus6pt minus2pt}%
  \setlength{\topsep}{4pt plus 1pt minus 2pt}%
  \setlength{\partopsep}{1pt plus .5pt minus .5pt}%
  \renewcommand{\section}{\@startsection{section}{1}{\z@}{-2ex plus -.5ex minus -.2ex}{3pt plus 2pt minus 1pt}{\fontsize{12}{14}\selectfont\bfseries\centering\textcolor{omniaccent}}}%
  \renewcommand{\subsection}{\@startsection{subsection}{2}{\z@}{-2ex plus -.5ex minus -.2ex}{3pt plus 2pt minus 1pt}{\fontsize{11}{12}\selectfont\bfseries\raggedright\textcolor{omniaccent}}}%
  \renewcommand{\paragraph}{\@startsection{paragraph}{4}{\z@}{-6pt plus -2pt minus -1pt}{-1em}{\normalsize\bfseries}}%
}
\makeatother

%% file: content/abstract.tex
Long-context LLM inference is increasingly constrained by the KV cache, whose memory footprint and per-step access cost grow with context length. To mitigate this bottleneck, KV retrieval preserves the complete historical cache for later access and dynamically selects a subset of KV pairs at each decode step. However, many existing retrieval methods reduce per-head selection cost by grouping tokens into pages and ranking pages rather than individual positions. We instead reduce full-history scoring along the head dimension. We find that each KV head can reuse token indices from one of a few source KV heads, yielding outputs closer to those under its own token-level top-$b$ indices than those from page-level proxies. Based on this observation, we propose SourceKV, which performs one-time offline calibration to select source heads and target-to-source routes. During decoding, only the selected source heads perform token-level scoring over the complete history; each KV head reuses its routed source indices and computes attention with its own retrieved KV pairs. Experiments on four long-context benchmarks and six models spanning dense, MoE, and hybrid-attention architectures show that SourceKV matches or outperforms all evaluated KV cache compression baselines while remaining close to FullKV, with 17.7\% lower decode latency than FreeKV on an A800 GPU at 128K context.

%% file: content/body.tex
\section{Introduction}

In recent years, the context windows of LLMs have expanded from 128K tokens to 1M tokens~\cite{qwen2025qwen25technicalreport,yang2025qwen251mtechnicalreport,zai2026glm52,deepseekai2026deepseekv4}, enabling them to handle complex tasks such as long-document processing, long-term dialogue, and repository-level software engineering~\cite{bai2024longbench,wu2025longmemeval,jimenez2024swebench,zan2025multiswebench}.
However, during autoregressive decoding, models need to retain the Key--Value cache of all historical tokens to avoid redundant computation~\cite{vaswani2017attention}.
As the context length grows, the memory footprint of the KV cache increases linearly.
Because LLM decoding is memory-bandwidth-bound, accessing a large-scale KV cache significantly slows down decoding~\cite{fu2024challenges,li2025kvcachesurvey,adnan2024keyformer,zhao2024alisa}.

Existing work mainly adopts two KV cache compression strategies to mitigate this problem: KV eviction and KV retrieval.
KV eviction reduces this cost by permanently discarding selected KV pairs~\cite{xiao2024efficient,zhang2023h2o,li2024snapkv}, but discarded tokens may become important again in later steps~\cite{liu2025clusterkv}; KV retrieval retains the complete KV cache and dynamically recalls a subset relevant to the current query during decoding~\cite{tang2024quest,liu2025clusterkv}, thereby avoiding permanent information loss.

Ideally, in KV retrieval, each KV head should compute attention scores over all historical tokens and retrieve the $b$ highest-scoring positions, referred to as its top-$b$ indices.
This provides fine-grained selection, but its computational cost is proportional to both the context length and the number of KV heads.
Many existing retrieval systems use page- or chunk-level summaries to reduce this cost~\cite{chen2024arkvale,sun2025shadowkv}.
These techniques reduce selection overhead by compressing candidate representations, but because critical tokens are often sparsely and non-contiguously distributed, coarse-grained retrieval may include irrelevant tokens or miss critical ones, causing the retrieval results to deviate from each KV head's own token-level top-$b$ indices~\cite{wang-etal-2025-fier,wu-etal-2025-tokenselect}.

We explore an orthogonal source of efficiency: instead of reducing computation along the \emph{token dimension}, we reduce full-history scoring along the \emph{head dimension}.
We find that token indices selected by a small set of \emph{source KV heads} allow many \emph{target KV heads} to closely approximate the outputs obtained using their own top-$b$ indices.

Based on this observation, we propose \textbf{SourceKV}, a decode-time KV retrieval method using calibrated head-level index sharing.
During offline calibration, SourceKV evaluates each source--target pair by comparing the target's output under the source-selected indices with its output under its own top-$b$ indices.
It minimizes the maximum output-approximation MSE via layer-segment dynamic programming to select source heads and routes.
At runtime, only the selected source heads perform token-level scoring over the complete history; routed target heads reuse the source-selected indices and retrieve their own KV pairs from the CPU cache.
Unlike prior index-sharing methods that target eviction, prefill-stage sparse attention, or layer-level retrieval~\cite{liu2025chunkkv,bai2026indexcache,wang2026proxyattn,hao2025omnikv}, SourceKV targets decode-time KV retrieval at head granularity.

Our contributions are:
\begin{itemize}

    \item We identify cross-head index transferability, showing that a KV head can reuse token-level top-$b$ indices selected by another KV head while closely preserving its own sparse attention output.

    \item We propose SourceKV, which offline-calibrates source heads and target-to-source routes, enabling only source heads to perform full-history scoring while target heads reuse source-selected token indices.

    \item SourceKV matches or exceeds all evaluated KV cache compression baselines while remaining close to FullKV, and reduces decode latency by 17.7\% relative to FreeKV.

\end{itemize}

\section{Related Work}

\paragraph{KV eviction.}
KV eviction reduces memory by retaining selected KV pairs and permanently evicting the rest. Static methods retain attention sinks and recent tokens~\cite{xiao2024efficient}. 
Head-aware methods retain the complete cache for selected retrieval heads~\cite{tang2025razorattention,xiao2025duoattention}, but history discarded by other heads cannot be recovered. 
Dynamic methods select important positions using attention statistics~\cite{zhang2023h2o,liu2023scissorhands,li2024snapkv,hu2025raas}. 
Other methods allocate cache budgets across layers and heads~\cite{cai2024pyramidkv,feng2025ada}. SourceKV instead preserves a complete CPU-side KV cache, allowing every head to retrieve its own historical KV pairs.

\paragraph{KV retrieval.}
KV retrieval retains the complete history and dynamically selects a subset for attention.
Quest~\cite{tang2024quest} and ArkVale~\cite{chen2024arkvale} use page-level summaries to select relevant regions, while ClusterKV~\cite{liu2025clusterkv} uses semantic clustering.
InfiniGen~\cite{lee2024infinigen} predicts next-layer positions using low-dimensional projections, ShadowKV~\cite{sun2025shadowkv} combines chunk-level selection with low-rank key reconstruction, and FreeKV~\cite{liu2026freekv} overlaps speculative retrieval with computation.
These methods reduce retrieval overhead through token grouping, compressed representations, or step-wise KV reuse.
SourceKV instead reduces full-history scoring across heads by sharing source-selected token indices.

\paragraph{Index reuse.}
ChunkKV~\cite{liu2025chunkkv} performs semantic chunk-based KV eviction with layer-wise index reuse.
IndexCache~\cite{bai2026indexcache} reduces DeepSeek Sparse Attention indexer overhead via cross-layer index reuse, while ProxyAttn~\cite{wang2026proxyattn} uses proxy heads for prefill-stage block selection. 
OmniKV~\cite{hao2025omnikv} performs KV retrieval through empirically selected filter layers.
In contrast, SourceKV targets decode-time KV retrieval, performs index sharing at KV-head granularity, and provides an explicit offline calibration procedure based on an attention-output approximation objective.

\section{Observations}
\label{sec:observations}

We begin with two empirical observations on cross-head index sharing, which motivate SourceKV.

\subsection{Cross-Head Index Sharing Preserves Attention Outputs}

Prior index-sharing methods focus on cross-layer or within-layer reuse~\cite{liu2025chunkkv,bai2026indexcache,wang2026proxyattn,hao2025omnikv,chen2025impress}; head-level transferability across layers remains unexplored.
We find that a KV head can reuse another head's top-$b$ indices while closely preserving its own sparse attention output.
To quantify this transferability, we conduct a decode-time analysis using Llama-3.1-8B-Instruct~\cite{grattafiori2024llama} on RULER niah\_single\_1~\cite{hsieh2024ruler} with a 2048-token budget.

We call the head selecting indices the \emph{source} $s$ and the head using them the \emph{target} $t$.
We refer to the layers containing the source and target heads as the \emph{source layer} $\ell_s$ and \emph{target layer} $\ell_t$, respectively.
Let $\mathbf{O}_t(I_s)$ and $\mathbf{O}_t(I_t)$ denote the target head's sparse attention outputs at a given decode step using the source head's top-$b$ indices and its own top-$b$ indices, respectively.
In both cases, the target uses its own queries, keys, and values.
We use MSE between $\mathbf{O}_t(I_s)$ and $\mathbf{O}_t(I_t)$ to measure the approximation error.
Since its scale differs across KV heads, we normalize by the target head's own output energy to enable cross-head comparison:
\begin{equation}
\mathrm{NMSE}=
\frac{\left\|\mathbf{O}_t(I_s)-\mathbf{O}_t(I_t)\right\|_F^2}
{\left\|\mathbf{O}_t(I_t)\right\|_F^2}.
\label{eq:observation_nmse}
\end{equation}
Figure~\ref{fig:layer_pair_signal_retention} groups the results by source and target layers over all causally valid pairs ($\ell_s\leq\ell_t$, $s\neq t$).
At each decode step, every target head in layer $\ell_t$ selects the source head in layer $\ell_s$ that minimizes its MSE; each cell reports the average of these per-head NMSE values within layer $\ell_t$, averaged over requests and decode steps.
As shown, every target layer has at least one source layer with layer-average NMSE below 1\%.
Source proximity also matters, with average NMSE at 1.03\% when source and target layers are one to four layers apart and rising to 4.67\% beyond eight layers.
When each head selects its best source head across all valid layers, the average NMSE is 0.39\% and the maximum is 8.79\%.
These results confirm that head-level index sharing closely preserves each head's own sparse attention output, and that nearby layers provide better sources.

\begin{center}
\centering
\includegraphics[width=0.67\linewidth]{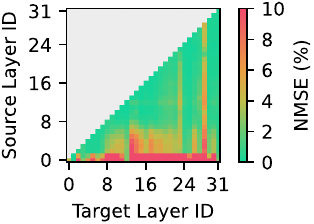}
\captionof{figure}{Average attention-output NMSE by layer pair.}
\label{fig:layer_pair_signal_retention}
\end{center}

\subsection{Index Sharing Is Head-Specific}

Building on this finding, we next study how to route each target head to a source head.
An intuitive strategy, same-ID routing, restricts candidates to earlier-layer heads with the same KV-head ID, selecting the lowest-MSE source per step.
We compare it with head-specific routing, which independently selects the lowest-MSE source for each target from causally valid layers per step.
We exclude the first layer, which has no earlier-layer same-ID source.
With the same dataset and setup, Table~\ref{tab:routing_structure_diagnostic} reports the maximum NMSE across target heads under both rules for Llama-3.1-8B-Instruct and Qwen3-8B~\cite{yang2025qwen3}.
Head-specific routing substantially outperforms same-ID routing across both models, showing that simple structural heuristics are insufficient for determining routes.

\begin{table}[!htbp]
\centering
\begingroup
\small
\setlength{\tabcolsep}{2pt}
\begin{tabular}{@{}lcc@{}}
\toprule
\textbf{Routing rule}
& \textbf{Llama-3.1-8B-Instruct $\downarrow$}
& \textbf{Qwen3-8B $\downarrow$} \\
\midrule
Same-ID routing
& 65.25\% & 57.59\% \\
\textbf{Head-specific routing}
& \textbf{6.32\%} & \textbf{11.82\%} \\
\bottomrule
\end{tabular}
\endgroup
\caption{Maximum NMSE across heads by routing rule.}
\label{tab:routing_structure_diagnostic}
\end{table}

\section{SourceKV}

The preceding observations establish that cross-head index sharing preserves attention outputs but requires per-head routing.
Existing KV retrieval methods reduce selection overhead by compressing each head's scoring state along the token dimension.
Our observations reveal a complementary opportunity: full-history scoring can be reduced along the head dimension via head-level index sharing based on a small source-head set.

\begin{figure*}[t]
    \centering
    \includegraphics[width=\textwidth]{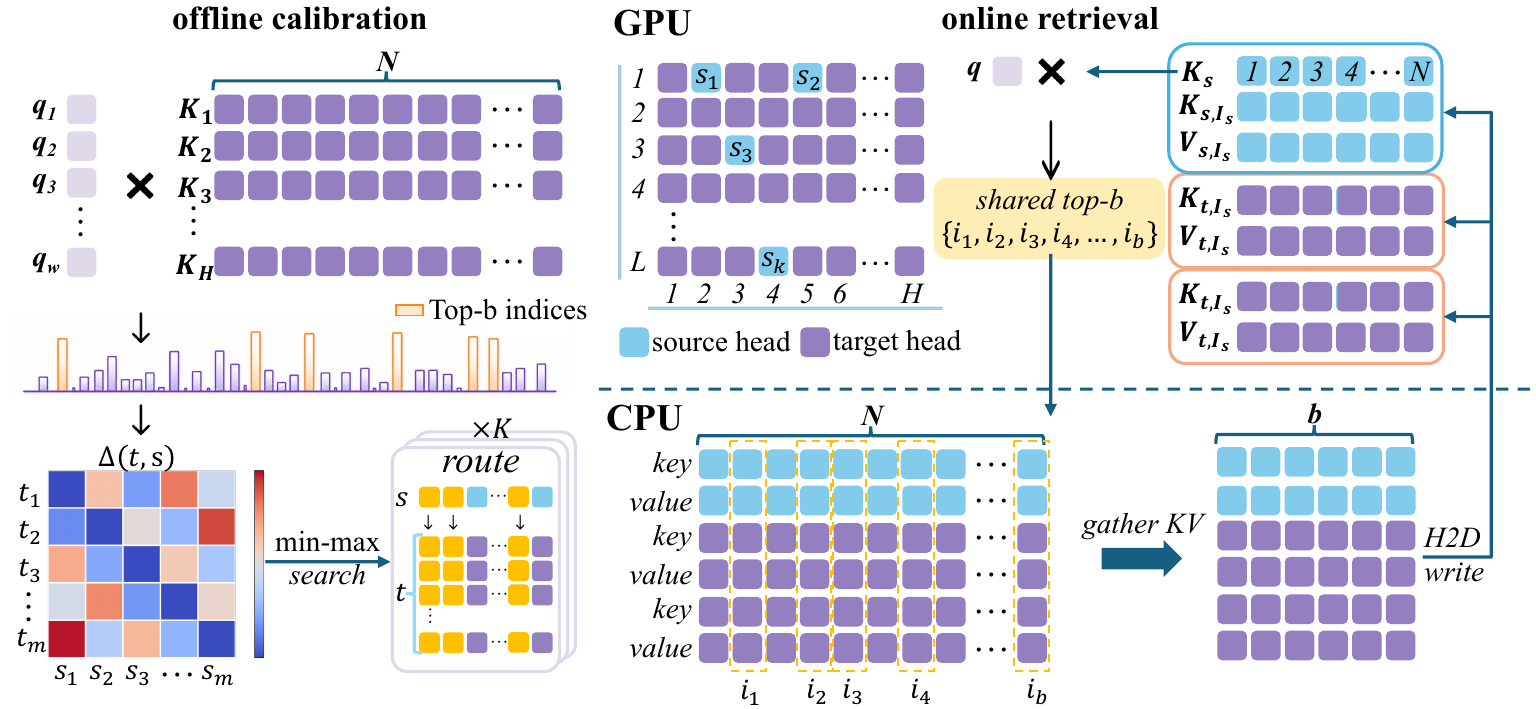}
    \caption{
    Overview of SourceKV.
    The left part illustrates offline calibration:
    candidate source heads perform token-level scoring, and the
    output-approximation MSE matrix is used to select source heads and construct the route map.
    The right part illustrates decode-time retrieval:
    selected source heads compute top-$b$ indices on the GPU,
    target heads reuse the routed indices, and retrieve their own KV pairs
    from the CPU cache.
    }
    \label{fig:sourcekv_overview}
\end{figure*}

To exploit this opportunity, SourceKV concentrates full-history scoring in $K$ source heads.
These source heads keep full GPU-resident keys; each target reuses the token-level indices produced by its routed source as retrieval addresses for its own KV pairs.
Source heads and target-specific routes are determined through offline calibration.
Figure~\ref{fig:sourcekv_overview} summarizes the offline calibration and decode-time retrieval workflow.

\subsection{Problem Formulation}

\paragraph{Notation.}
We denote scalars and indices by italic letters (e.g., $b$ and $t$),
vectors by bold lowercase letters (e.g., $\mathbf{a}_s$),
matrices by bold uppercase letters (e.g., $\mathbf{Q}_t$),
and sets by calligraphic letters (e.g., $\mathcal{S}$).
Named operators are set in upright roman type
(e.g., $\operatorname{TopB}(\mathbf{a}_s,b)$).

Let $L$ be the number of Transformer layers with KV heads, counting only full-attention layers in hybrid architectures, and $H$ the number of KV heads per such layer.
Let $\mathcal{H}=\{0,\ldots,H-1\}$ and $\mathcal{M}=\{0,\ldots,L-1\}\times\mathcal{H}$ denote the within-layer KV-head IDs and all $m=LH$ KV heads, respectively.
We use $t,s\in\mathcal{M}$ for target and candidate source heads, with $\mathrm{layer}((\ell,h))=\ell$.

Let $\mathcal{G}_t$ be the query heads that share KV head $t$.
Let $N$ be the number of historical positions and, for target head $t$ in layer $\ell=\mathrm{layer}(t)$, let $a_{\ell,g,q}(j)$ denote the causal FullKV attention probability from query head $g$ at query position $q$ to historical position $j$.
We aggregate these query-head probabilities into a per-query KV-head score vector:
\begin{equation}
[\mathbf{a}_{t,q}]_j=|\mathcal{G}_t|^{-1}\sum_{g\in\mathcal{G}_t} a_{\ell,g,q}(j),
\qquad j\in\{1,\ldots,N\}.
\label{eq:kv_head_score}
\end{equation}
At a decode step, $q$ is the current query position; we write $\mathbf{a}_t=\mathbf{a}_{t,q}$ and define the source score $\mathbf{a}_s$ analogously.
Given retrieval budget $b$, a candidate source head $s$ selects $\mathcal{I}_s=\operatorname{TopB}(\mathbf{a}_s,b)$ from the $N$ historical positions.

For any selected token set $\mathcal{I}$, define the causally masked attention output of target head $t$ over $\mathcal{I}$ as
\begin{equation}
\mathbf{O}_t(\mathcal{I})=\operatorname{softmax}\!\left(\mathbf{Q}_t\mathbf{K}_{t,\mathcal{I}}^{\top}/\sqrt{d_h}\right)\mathbf{V}_{t,\mathcal{I}},
\label{eq:sparse_output}
\end{equation}
where $d_h$ is the head dimension, $\mathbf{Q}_t$ contains the current queries in $\mathcal{G}_t$, and $\mathbf{K}_{t,\mathcal{I}},\mathbf{V}_{t,\mathcal{I}}$ are $t$'s own KV pairs at positions $\mathcal{I}$.
The reference set for $t$ is $\mathcal{I}_t=\operatorname{TopB}(\mathbf{a}_t,b)$.

A natural routing heuristic is the target attention-mass gap:
\begin{equation}
\Delta_{\mathrm{mass}}(t,s)
=
\sum_{j\in \mathcal{I}_t}[\mathbf{a}_t]_j
-
\sum_{j\in \mathcal{I}_s}[\mathbf{a}_t]_j.
\label{eq:mass_gap}
\end{equation}
Since the attention-mass gap omits value vectors and softmax renormalization over the selected set, SourceKV calibrates routes using pairwise output-approximation MSE over $\mathcal{D}_{\mathrm{cal}}$, defined as
\begin{equation}
\Delta(t,s)=\mathbb{E}_{i\sim\mathcal{D}_{\mathrm{cal}}}
\operatorname{MSE}\!\left(\mathbf{O}_t^{(i)}(\mathcal{I}_s^{(i)}),
\mathbf{O}_t^{(i)}(\mathcal{I}_t^{(i)})\right),
\label{eq:loss}
\end{equation}
where $\mathbf{O}_t^{(i)}$ denotes Eq.~\ref{eq:sparse_output} on calibration sample $i$.
The unconstrained objective chooses a size-$K$ source set $\mathcal{S}$ and a route map $r$, where $r(t)$ denotes the source assigned to target $t$:
\begin{equation}
\min_{\mathcal{S},r}\ \max_t\Delta(t,r(t)).
\label{eq:unstructured_objective}
\end{equation}
We use this maximum-MSE criterion because averaging can mask a small number of heads with large MSE.
Here $r(t)\in\mathcal{S}$ and $\mathrm{layer}(r(t))\le\mathrm{layer}(t)$ for every target head $t$.

\subsection{Source Head Search}
\label{sec:source_head_search}

Exhaustively enumerating the unstructured source sets in
Eq.~\ref{eq:unstructured_objective} is impractical. For Llama-3.1-8B-Instruct, the search space contains
$\binom{m}{K}=\binom{256}{16}\approx 10^{25}$ candidate
source sets even before target-to-source routing is considered.
Guided by the layer locality observed in Figure~\ref{fig:layer_pair_signal_retention}, SourceKV restricts source selection and routing to a layer-segment configuration, thereby reducing this search space.
Let $\Pi=\bigl((\ell_\tau,\mathcal{A}_\tau)\bigr)_{\tau=1}^{R}$, with $R\ge1$, source layers $0=\ell_1<\cdots<\ell_R<L$, and index sets $\mathcal{A}_\tau\subseteq\mathcal{H}$.
The corresponding source sets are $\mathcal{S}_\tau=\{(\ell_\tau,h):h\in\mathcal{A}_\tau\}$ and $\mathcal{S}=\bigcup_{\tau=1}^{R}\mathcal{S}_\tau$.
Setting $\ell_{R+1}=L$, source layer $\ell_\tau$ serves the contiguous target-layer segment $[\ell_\tau,\ell_{\tau+1})$, whose targets satisfy
\begin{equation}
\ell_\tau\le\mathrm{layer}(t)<\ell_{\tau+1}
\quad\Longrightarrow\quad r(t)\in\mathcal{S}_\tau.
\label{eq:segment_routing}
\end{equation}
We require $\sum_{\tau=1}^{R}|\mathcal{A}_\tau|=K$ and $1\le|\mathcal{A}_\tau|\le U$ for every $\tau$.
Define $\mathcal{S}_{\Pi}(t)=\mathcal{S}_\tau$ for $\ell_\tau\le\mathrm{layer}(t)<\ell_{\tau+1}$.
The structured source-selection objective is
\begin{equation}
\min_{\Pi}\max_t
\min_{s\in\mathcal{S}_{\Pi}(t)}
\Delta(t,s).
\label{eq:objective}
\end{equation}
After selecting $\Pi$, we define the route map as
$r(t)=\arg\min_{s\in\mathcal{S}_{\Pi}(t)}\Delta(t,s)$.
Algorithm~\ref{alg:source_head_calibration} summarizes the offline calibration procedure that selects the source heads and constructs the route map.
For sample $i$, let $\mathcal{Q}^{(i)}$ denote its last $W$ prompt positions, and define $\mathcal{W}^{(i)}(j)=\{q\in\mathcal{Q}^{(i)}:j\le q\}$ as the observation queries that can causally attend to position $j$.
For each candidate source head $s$, SourceKV averages the per-query scores from Eq.~\ref{eq:kv_head_score} over the valid observation-window queries:
\begin{equation}
[\hat{\mathbf{a}}_s^{(i)}]_j
=
\frac{1}{|\mathcal{W}^{(i)}(j)|}
\sum_{q\in\mathcal{W}^{(i)}(j)}
[\mathbf{a}_{s,q}^{(i)}]_j.
\label{eq:calibration_signal}
\end{equation}
Setting $s=t$ gives $\hat{\mathbf{a}}_t^{(i)}$; the source and reference index sets are
\begin{equation}
\mathcal{I}_s^{(i)}=\operatorname{TopB}(\hat{\mathbf{a}}_s^{(i)},b),
\quad
\mathcal{I}_t^{(i)}=\operatorname{TopB}(\hat{\mathbf{a}}_t^{(i)},b).
\label{eq:calibration_indices}
\end{equation}
During calibration, $\mathbf{Q}_t$ in Eq.~\ref{eq:sparse_output} stacks all query heads in $\mathcal{G}_t$ over $\mathcal{Q}^{(i)}$.
For DP transitions, define the segment cost
$\Phi(\ell,e,\mathcal{A})=
\max_{t:\,\ell\le\mathrm{layer}(t)<e}
\min_{h\in\mathcal{A}}\Delta(t,(\ell,h))$.

\begin{algorithm}[tb]
\caption{SourceKV offline calibration}
\label{alg:source_head_calibration}
\begin{algorithmic}[1]
\Statex \textbf{Input:} $\mathcal{D}_{\mathrm{cal}}$, budget $b$, source-head count $K$, cap $U$.
\Statex \textbf{Output:} Source heads $\mathcal{S}$ and route map $r$.
\State Estimate top-$b$ index sets for all KV heads on $\mathcal{D}_{\mathrm{cal}}$.
\State Build the causally valid output-approximation MSE matrix from $\Delta(t,s)$ with Eq.~\ref{eq:loss}.
\State Enumerate allowed within-layer source subsets and compute segment costs $\Phi(\ell,e,\mathcal{A})$.
\State Solve Eq.~\ref{eq:objective} by layer-segment DP over $\Phi$ to obtain $\Pi$ and its source set $\mathcal{S}$.
\State Assign each target head $t$ to its lowest-MSE allowed source $r(t)$ under $\Pi$.
\end{algorithmic}
\end{algorithm}

\paragraph{Structured Optimality.}
Let $\mathbf{D}[e,k]$ denote the minimum attainable maximum MSE over layers $0,\ldots,e-1$ using exactly $k$ source heads, with $\mathbf{D}[0,0]=0$ and all other states set to $+\infty$.
Extending $\mathbf{D}[\ell,k]$ by a segment $[\ell,e)$ with subset $\mathcal{A}$ gives candidate cost $\max\{\mathbf{D}[\ell,k],\Phi(\ell,e,\mathcal{A})\}$ for $\mathbf{D}[e,k+|\mathcal{A}|]$.
Since the structured objective is the maximum of the segment costs, minimizing these candidates and backtracking from $\mathbf{D}[L,K]$ yields an optimal $\Pi$ for Eq.~\ref{eq:objective} among segmented configurations.

\paragraph{Complexity.}
Let \mbox{$C_{\mathrm{enum}}=\sum_{\nu=1}^{U}\binom{H}{\nu}$}. Precomputing $\Phi$ costs $O(L^2C_{\mathrm{enum}}H^2)$. The DP then uses $O(KL^2C_{\mathrm{enum}})$ transitions and
$O(LK+L^2C_{\mathrm{enum}})$ workspace, excluding the MSE matrix. For Llama-3.1-8B-Instruct ($L=32$, $H=8$, $K=16$, $U=2$), this gives $C_{\mathrm{enum}}=36$ and about $5.9{\times}10^5$ DP transitions. For prompt length $N$ and common GQA group size $G=|\mathcal{G}_t|$~\cite{ainslie2023gqa}, computing observation-window scores costs $O(|\mathcal{D}_{\mathrm{cal}}|mGWN d_h)$, and constructing pairwise MSEs costs $O(|\mathcal{D}_{\mathrm{cal}}|m^2GWb d_h)$.

\subsection{Decode-Time Retrieval}

At decode step $d$, each source head scores all historical positions using its GPU-resident full keys and GQA queries, averages the probabilities across query heads to obtain $\mathbf{a}_{s,d}$, and selects $\mathcal{I}_{s,d}=\operatorname{TopB}(\mathbf{a}_{s,d},b)$. Each KV head $t$ reuses only the indices produced by its routed source $r(t)$ and fetches its own missing KV pairs from the CPU. Algorithm~\ref{alg:decode_time_retrieval} summarizes this process.

\begin{algorithm}[tb]
\caption{SourceKV decode-time retrieval}
\label{alg:decode_time_retrieval}
\begin{algorithmic}[1]
\Statex \textbf{Input:} Decode queries at step $d$, source heads $\mathcal{S}$, route map $r$, source keys, full KV cache, budget $b$.
\Statex \textbf{Output:} Updated compact KV cache.
\For{each layer $\ell$}
\For{each source head $s \in \mathcal{S}$ of layer $\ell$}
\State Score all positions and set $\mathcal{I}_{s,d}=\operatorname{TopB}(\mathbf{a}_{s,d},b)$.
\State For all $t$ with $r(t)=s$, retain and fetch the KV pairs of $t$ at $\mathcal{I}_{s,d}\cap\mathcal{I}_{s,d-1}$ and $\mathcal{I}_{s,d}\setminus\mathcal{I}_{s,d-1}$, respectively.
\EndFor
\State Run attention with the updated compact KV cache.
\EndFor
\end{algorithmic}
\end{algorithm}

\section{Experiments}
\label{sec:experiments}

\subsection{Experimental Setup}
\label{sec:experimental_setup}

\paragraph{Models.}
We evaluate SourceKV on six open-weight LLMs: Llama-3.1-8B-Instruct~\cite{grattafiori2024llama}, Qwen3-8B~\cite{yang2025qwen3}, Qwen3.5-9B~\cite{qwen3.5}, Qwen3-30B-A3B~\cite{yang2025qwen3}, Phi-4-mini-instruct~\cite{abouelenin2025phi}, and Llama-3-8B-262K~\cite{gradientlongcontextllama3}.
These models cover dense, mixture-of-experts, and hybrid-attention architectures.

\paragraph{Baselines.}
We follow the native cache-budget definitions of baselines and evaluate SourceKV under two protocols.
Under the \emph{fixed-cache protocol}, the compact cache contains a total of $b$ KV positions per head, including both prompt and generated tokens;
we compare SourceKV with Quest~\cite{tang2024quest}, FreeKV~\cite{liu2026freekv}, and ArkVale~\cite{chen2024arkvale}.
Under the \emph{prefill-only protocol}, the compact cache contains $b$ prompt KV positions per head on average, while all generated KV pairs are appended without compression; we compare SourceKV with SnapKV~\cite{li2024snapkv}, PyramidKV~\cite{cai2024pyramidkv}, AdaKV~\cite{feng2025ada}, ShadowKV~\cite{sun2025shadowkv}, and OmniKV~\cite{hao2025omnikv}.

\paragraph{Benchmarks.}
We evaluate four long-context capabilities.
RULER~\cite{hsieh2024ruler} evaluates synthetic retrieval and reasoning at 32K context.
LongBench-v2~\cite{bai2025longbench} evaluates multiple-choice long-context reasoning.
Loong~\cite{wang2024leave} evaluates multi-document question answering using Qwen3-32B~\cite{yang2025qwen3} as the judge.
LongProc~\cite{ye2025longproc} evaluates long procedural generation and we use its 2K-output subset.
We report the aggregate metric for each benchmark.

\paragraph{Implementation.}
All experiments use greedy decoding on a server with a single NVIDIA A800 80GB GPU and an Intel(R) Xeon(R) Platinum 8358 CPU connected over PCIe 4.0.
Decode-time retrieval uses FlashInfer~\cite{ye2025flashinfer} and custom C++/CUDA kernels.
For each model and budget, SourceKV performs one-time offline calibration on 100 32K-context examples generated with the official RULER niah\_multikey\_3 task template and disjoint from all evaluation data.
Calibration uses $W=32$, a per-layer cap of $U=2$, and a default source-head count of $K=LH/16$; the resulting source-head set and route map are reused unchanged across benchmarks and requests under that budget.

\subsection{Retrieval Proxy Approximation Error}

We evaluate how well SourceKV's calibrated source heads represent target-head retrieval decisions by comparing its head-level index sharing with existing page- and chunk-level retrieval proxies.
We use each head's own top-$b$ sparse output as the reference and measure output-approximation MSE under the indices selected by each method.
On LongProc HTML2TSV-2K with Llama-3.1-8B-Instruct at a 2048-token budget, Figure~\ref{fig:retrieval_signal} reports, at each decode step, the maximum MSE across heads within each request, averaged across requests.
SourceKV achieves the lowest MSE throughout decoding, demonstrating that head-level index sharing more closely approximates the outputs of per-head token selection than page- and chunk-level proxies.

\begin{center}
\centering
\includegraphics[width=0.98\linewidth]{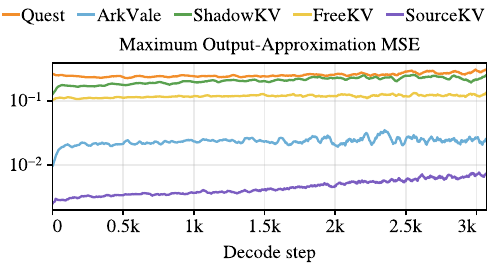}
\captionof{figure}{
Decode-time maximum output MSE across heads.
}
\label{fig:retrieval_signal}
\end{center}

\subsection{Main Comparison with KV Retrieval Methods}

We compare SourceKV with representative retrieval baselines under the fixed-cache protocol with a budget of 2048 tokens.
As shown in Table~\ref{tab:main}, SourceKV achieves the best accuracy among retrieval baselines across all benchmark--model pairs.
It also closely matches or slightly exceeds the uncompressed FullKV reference, demonstrating that head-level index sharing preserves long-context performance and may mildly regularize attention under a compact cache.

\begin{center}
\begingroup
\small
\setlength{\tabcolsep}{2.5pt}
\begin{tabular}{lccccc}
\toprule
\textbf{Benchmark} & \textbf{FullKV} & \textbf{Quest} & \textbf{FreeKV}
& \textbf{ArkVale} & \textbf{SourceKV} \\
\cmidrule{1-6}
\multicolumn{6}{c}{\textit{Llama-3.1-8B-Instruct}} \\
RULER    & 85.75 & 78.66 & 75.86 & 81.58 & \textbf{87.70} \\
LongBench-v2 & 29.03 & 29.22 & 29.22 & 29.03 & \textbf{29.82} \\
Loong    & 31.34 & 26.26 & 26.99 & 29.09 & \textbf{30.50} \\
LongProc & 19.64 & 12.49 & 14.28 & 17.96 & \textbf{18.11} \\
\cdashline{1-6}
\multicolumn{6}{c}{\textit{Qwen3-8B}} \\
RULER    & 89.59 & 83.82 & 75.48 & 85.16 & \textbf{88.74} \\
LongBench-v2 & 33.60 & 31.81 & 31.81 & 32.80 & \textbf{32.80} \\
Loong    & 27.25 & 22.72 & 21.48 & 25.54 & \textbf{26.80} \\
LongProc & 42.54 & 35.68 & 31.42 & 38.45 & \textbf{40.24} \\
\bottomrule
\end{tabular}
\endgroup
\captionof{table}{Main comparison under the fixed-cache protocol with a budget of 2048 tokens.}
\label{tab:main}
\end{center}

\subsection{Generalization Across Models}

In Table~\ref{tab:model_generalization}, we further evaluate SourceKV
on Qwen3.5-9B, Qwen3-30B-A3B, and Phi-4-mini-instruct against ArkVale,
the strongest baseline. These models cover
dense, mixture-of-experts, and hybrid-attention architectures.
SourceKV matches or exceeds ArkVale on all six model--benchmark pairs
while remaining close to FullKV.

\begin{center}
\begingroup
\small
\setlength{\tabcolsep}{1.8pt}
\begin{tabular}{@{}llccc@{}}
\toprule
\textbf{Model} & \textbf{Benchmark}
& \textbf{FullKV}
& \textbf{ArkVale}
& \textbf{SourceKV} \\
\midrule
\multirow{2}{*}{Qwen3.5-9B}
& RULER    & 93.69 & 93.37 & \textbf{93.40} \\
& LongBench-v2 & 35.39 & 34.59 & \textbf{35.19} \\
\midrule
\multirow{2}{*}{Qwen3-30B-A3B}
& RULER    & 87.41 & 84.13 & \textbf{88.16} \\
& LongBench-v2 & 33.00 & 32.80 & \textbf{32.80} \\
\midrule
\multirow{2}{*}{Phi-4-mini-instruct}
& RULER    & 82.44 & 77.76 & \textbf{80.24} \\
& LongBench-v2 & 28.83 & 29.82 & \textbf{30.22} \\
\bottomrule
\end{tabular}
\endgroup
\captionof{table}{Generalization across models under the fixed-cache protocol with a budget of 2048 tokens.}
\label{tab:model_generalization}
\end{center}

\subsection{Budget Sensitivity}

We evaluate SourceKV under the fixed-cache protocol with tighter budgets of 512 and 1024 tokens on Llama-3.1-8B-Instruct.
As shown in Table~\ref{tab:budget_sensitivity}, SourceKV exceeds ArkVale on both RULER and LongBench-v2 at both budgets.
These results indicate that calibrated source-head routing remains effective under tighter cache constraints.

\begin{center}
\begingroup
\small
\setlength{\tabcolsep}{5.5pt}
\begin{tabular}{llccc}
\toprule
\textbf{Budget} & \textbf{Benchmark}
& \textbf{FullKV}
& \textbf{ArkVale}
& \textbf{SourceKV} \\
\midrule
\multirow{2}{*}{512}
& RULER    & 85.75 & 72.39 & \textbf{86.28} \\
& LongBench-v2 & 29.03 & 30.42 & \textbf{30.62} \\
\midrule
\multirow{2}{*}{1024}
& RULER    & 85.75 & 77.47 & \textbf{87.83} \\
& LongBench-v2 & 29.03 & 28.83 & \textbf{29.82} \\
\bottomrule
\end{tabular}
\endgroup
\captionof{table}{Budget sensitivity on Llama-3.1-8B-Instruct.}
\label{tab:budget_sensitivity}
\end{center}

\subsection{Comparison under the Prefill-Only Protocol}

We also compare SourceKV with representative compression baselines under the prefill-only protocol with a budget of 2048 tokens.
As shown in Table~\ref{tab:prefill_only_compression_main}, SourceKV achieves the best accuracy among the evaluated compression methods on both models.
These results show that calibrated source-head routing remains effective under the prefill-only protocol.

\begin{center}
\begingroup
\small
\setlength{\tabcolsep}{4.4pt}
\begin{tabular}{ccccc}
\toprule
\textbf{SnapKV} & \textbf{PyramidKV}
& \textbf{AdaKV} & \textbf{ShadowKV} & \textbf{SourceKV} \\
\cmidrule{1-5}
\multicolumn{5}{c}{\textit{Llama-3.1-8B-Instruct}} \\
78.96 & 74.20 & 79.78 & 84.97 & \textbf{87.62} \\
\cdashline{1-5}
\multicolumn{5}{c}{\textit{Qwen3-8B}} \\
73.03 & 62.62 & 73.43 & 85.25 & \textbf{88.81} \\
\bottomrule
\end{tabular}
\endgroup
\captionof{table}{Comparison on RULER under the prefill-only protocol with a budget of 2048 tokens.}
\label{tab:prefill_only_compression_main}
\end{center}

\subsection{Comparison with OmniKV}

We evaluate OmniKV separately because its released configurations for the prefill-only protocol are model-specific and do not provide a search procedure for arbitrary models.
For Llama-3-8B-262K and Llama-3.1-8B-Instruct, we use the corresponding released OmniKV configurations and evaluate SourceKV under the prefill-only protocol with a budget of 2048 tokens.
As shown in Table~\ref{tab:omnikv_main}, SourceKV achieves higher accuracy than OmniKV on both models; SourceKV's Layer-Level Search ablation in Table~\ref{tab:ablation_main} further supports the importance of head-level routing granularity.

\begin{center}
\begingroup
\small
\setlength{\tabcolsep}{3.6pt}
\begin{tabular}{lccc}
\toprule
\textbf{Model} & \textbf{Method} & \textbf{RULER} & \textbf{LongBench-v2} \\
\midrule
\multirow{3}{*}{Llama-3-8B-262K}
& FullKV            & 82.78 & 31.01 \\
& OmniKV            & 81.04 & 22.07 \\
& \textbf{SourceKV} & \textbf{82.79} & \textbf{30.82} \\
\midrule
\multirow{3}{*}{Llama-3.1-8B-Instruct}
& FullKV            & 85.75 & 29.03 \\
& OmniKV            & 82.58 & 24.25 \\
& \textbf{SourceKV} & \textbf{87.62} & \textbf{30.02} \\
\bottomrule
\end{tabular}
\endgroup
\captionof{table}{Comparison with OmniKV under the prefill-only protocol with a budget of 2048 tokens.}
\label{tab:omnikv_main}
\end{center}

\subsection{Efficiency Evaluation}
\label{sec:efficiency}

We evaluate SourceKV in terms of end-to-end generation time, decode latency breakdown,
and memory-matched generation throughput.
All experiments in this subsection use Llama-3.1-8B-Instruct under the fixed-cache protocol with a budget of 2048 tokens.

\paragraph{End-to-End Generation Time under Long Contexts.}
To assess end-to-end inference efficiency, we compare SourceKV with KV retrieval baselines across batch sizes in a long-input setting (32K input, 512 output) and a long-generation setting (600 input, 16K output).
Figure~\ref{fig:long_context_generation_time} shows that SourceKV achieves up to 1.11$\times$ and
1.13$\times$ speedups over FreeKV in the long-input and long-generation settings, respectively.
Compared with the released ArkVale implementation, the corresponding speedups reach
9.61$\times$ and 17.12$\times$.

\begin{center}
\includegraphics[width=0.98\linewidth]{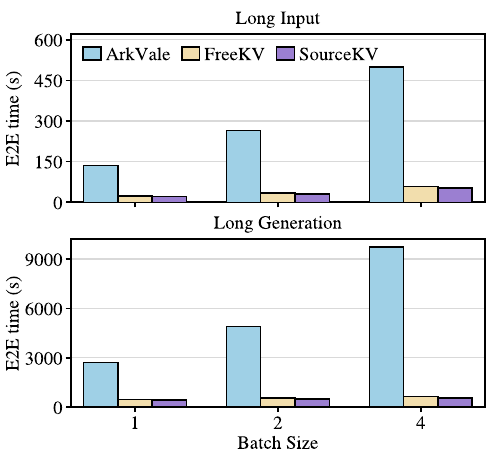}
\captionof{figure}{End-to-end latency comparison.}
\label{fig:long_context_generation_time}
\end{center}

\paragraph{Decode Latency Breakdown.}
As shown in Table~\ref{tab:sourcekv_decode_breakdown_main}, ArkVale incurs the highest latency due to fragmented CPU-to-GPU recall transfers. FreeKV resolves fragmented transfers via hybrid CPU--GPU memory layouts and overlaps selection and recall with preceding computation through speculative retrieval. However, speculation introduces GPU resource contention that raises overhead in other pipeline stages. By concentrating full-history scoring in source heads on a few layers, SourceKV reduces kernel-launch overhead and matches the selection latency of FreeKV without requiring speculation. For KV recall, SourceKV scatters selected KV pairs directly into the compact GPU cache without an intermediate GPU staging buffer, yielding lower recall latency than FreeKV. Overall, SourceKV reduces total decode latency by 17.7\% relative to FreeKV, from 45.26 to 37.26\,ms/token.

\begin{center}
\begingroup
\setlength{\tabcolsep}{8pt}
\begin{tabular}{@{}ccccc@{}}
\toprule
\textbf{Method} & \textbf{Selection} & \textbf{KV recall} & \textbf{Other} & \textbf{Total} \\
\midrule
ArkVale & 14.87 & 274.89 & 18.32 & 308.08 \\
FreeKV & 9.12 & 11.55 & 24.59 & 45.26 \\
SourceKV & 9.24 & 8.73 & 19.29 & 37.26 \\
\bottomrule
\end{tabular}
\endgroup
\captionof{table}{Decode latency breakdown at 128K input and 512 output (ms/token).}
\label{tab:sourcekv_decode_breakdown_main}
\end{center}

\paragraph{Generation Throughput.}
To evaluate memory-limited serving, we use the KV-related GPU state of FullKV at batch size 1 as the reference memory limit.
For each context length, we select the largest SourceKV batch size whose aggregate KV-related GPU state, including retrieval-scoring state, does not exceed this limit.
SourceKV supports batch sizes of 10, 16, and 21 at 32K, 64K, and 128K, respectively, achieving 1.78$\times$, 1.88$\times$, and 1.90$\times$ the aggregate throughput of FullKV at batch size 1.

\begin{center}
\begingroup
\small
\setlength{\tabcolsep}{2.8pt}
\begin{tabular}{@{}lcccccc@{}}
\toprule
 & \multicolumn{2}{c}{\textbf{FullKV}} & \multicolumn{3}{c}{\textbf{SourceKV}} & \\
\cmidrule(lr){2-3}\cmidrule(lr){4-6}
\textbf{Context} & tokens/s & KV (GiB) & Batch & tokens/s & KV (GiB) & \textbf{Gain} \\
\midrule
32K  & 58.93 & 4.00 & 10 & 104.64 & 3.75 & 1.78$\times$ \\
64K  & 52.61 & 8.00 & 16 & 98.87 & 8.00 & 1.88$\times$ \\
128K & 41.92 & 16.00 & 21 & 79.59 & 15.75 & 1.90$\times$ \\
\bottomrule
\end{tabular}
\endgroup
\captionof{table}{Memory-matched generation throughput.}
\label{tab:generation_throughput}
\end{center}

\subsection{Ablation Studies}

All ablations use Llama-3.1-8B-Instruct under the fixed-cache protocol with a budget of 2048 tokens.
Table~\ref{tab:ablation_main} evaluates four SourceKV design variants.
\textbf{Random Source} uniformly samples $K$ source heads under the same routing rule; we report the mean over seeds 42, 43, and 44.
\textbf{Layer-Level Search} restricts source selection to layer-level candidates.
Each source layer uses all $H$ KV heads, so allocating $K$ heads yields $K/H=L/16$ source layers, with induced MSE
\begin{equation}
\Delta_{\mathrm{layer}}(t,\ell)=\min_{s:\,\mathrm{layer}(s)=\ell}\Delta(t,s).
\label{eq:layer_ablation}
\end{equation}
\textbf{Unconstrained Greedy} uses the same source-head count $K$ without segment or per-layer constraints, iteratively adding the causally valid source head that minimizes the current maximum MSE.
\textbf{Attention-Mass Gap} replaces output-approximation MSE with Eq.~\ref{eq:mass_gap}, averaged over $\mathcal{D}_{\mathrm{cal}}$.

As shown in Table~\ref{tab:ablation_main}, Random Source is 28.25 RULER points below the default configuration, indicating that index sharing alone is insufficient without calibrated source selection.
Layer-Level Search reduces the score by 10.24 points, confirming that head-level search granularity is necessary. Unconstrained Greedy trails the exact segmented DP by 0.66 points despite its less constrained search space.
Replacing output-approximation MSE with the attention-mass gap reduces the score by 1.36 points, supporting the use of output-level calibration.

\begin{center}
\begingroup
\small
\setlength{\tabcolsep}{8pt}
\begin{tabular}{llc}
\toprule
\textbf{Factor} & \textbf{Variant} & \textbf{RULER} \\
\midrule
 & \textbf{SourceKV (default)} & \textbf{87.70} \\
\midrule
\textit{Source-head selection} & Random Source & 59.45 \\
\textit{Search granularity} & Layer-Level Search & 77.46 \\
\textit{Search strategy} & Unconstrained Greedy & 87.04 \\
\textit{Calibration objective} & Attention-Mass Gap & 86.34 \\
\bottomrule
\end{tabular}
\endgroup
\captionof{table}{SourceKV ablations on RULER.}
\label{tab:ablation_main}
\end{center}

Figure~\ref{fig:source_budget_ablation} shows the effect of source-head count on task accuracy.
On RULER niah\_multikey\_3, accuracy approaches FullKV by $K{=}4$ and remains stable thereafter, while LongBench-v2 remains close to FullKV throughout the evaluated range.
This indicates that source-head coverage requirements vary across tasks in this experiment.
Accordingly, smaller $K$ may suit workloads less sensitive to source-head coverage or under tighter GPU-memory constraints.
We therefore set $K{=}LH/16$ as a uniform source-head fraction across architectures, matching the retrieval-state memory of Quest, ArkVale, and FreeKV with their default 32-token pages.

\begin{center}
\includegraphics[width=0.98\linewidth]{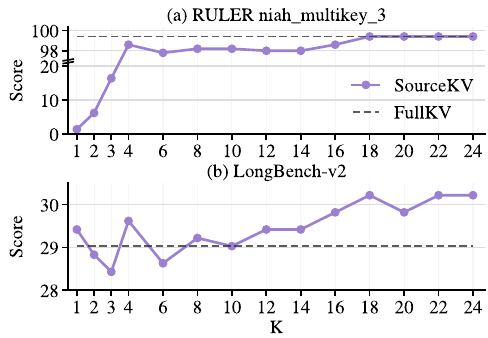}
\captionof{figure}{Source-head count ablation.}
\label{fig:source_budget_ablation}
\end{center}
\section{Conclusion}

We presented SourceKV, a decode-time KV retrieval method that reduces full-history scoring across KV heads through head-level index sharing. The underlying cross-head index transferability allows each head to closely preserve its own sparse attention output using indices selected by its routed source head. Across multiple long-context benchmarks and models spanning dense, MoE, and hybrid-attention architectures, SourceKV matches or outperforms all evaluated KV cache compression baselines while remaining close to FullKV. On an A800 at 128K context, SourceKV reduces decode latency by 17.7\% relative to FreeKV. These results demonstrate that the head dimension provides an effective optimization axis for decode-time KV retrieval, complementary to existing approaches that reduce selection cost along the token dimension.

\section*{Acknowledgments} This work was supported by the New Generation Artificial Intelligence--National Science and Technology Major Project (No. 2025ZD0122704), the National Natural Science Foundation of China (No. 62576299), the Fundamental Research Funds for the Central Universities, the Xiaomi Young Talents Program, and the Xiamen Municipal Science and Technology Bureau, China (No. 3502ZC-QXT2024009).